\documentclass[preprint,11pt,nopreprintline]{elsarticle}
\usepackage[T1]{fontenc}
\usepackage{lmodern,microtype}
\usepackage[a4paper,margin=25mm]{geometry}
\usepackage{amsmath,amssymb,booktabs,tabularx,graphicx,xcolor}
\usepackage{subcaption}
\biboptions{numbers,sort&compress}
\usepackage[hidelinks]{hyperref}
\graphicspath{{figures/}}
\definecolor{ink}{HTML}{162e42}
\newcommand{\tr}{^{\mathsf T}}
\newcommand{\RFixed}{0.138}
\newcommand{\RAdaptive}{0.128}
\newcommand{\RGreedy}{0.146}
\newcommand{\RRandom}{0.159}
\newcommand{\RDelta}{-0.010}
\newcommand{\RDeltaLo}{-0.042}
\newcommand{\RDeltaHi}{0.018}
\newcommand{\PriorFixed}{0.108}
\newcommand{\PriorAdaptive}{0.107}
\newcommand{\RFixedCoverage}{60.3}
\newcommand{\RAdaptiveCoverage}{61.0}
\newcommand{\RAdaptiveWrong}{7}
\newcommand{\RFixedWrong}{8}

\newcommand{\RAdaptiveRejectCompound}{3}
\newcommand{\RFixedRejectCompound}{4}
\newcommand{\RAdaptiveRejectKnown}{6}
\newcommand{\RFixedRejectKnown}{7}
\newcommand{\FAdaptive}{0.148}
\newcommand{\FFixed}{0.133}
\newcommand{\FEmpirical}{0.094}

\newcommand{\FAdaptiveBand}{63}
\newcommand{\FFixedBand}{64}
\newcommand{\FEmpiricalBand}{62}
\newcommand{\FAdaptiveWidth}{0.60}
\newcommand{\FFixedWidth}{0.66}
\newcommand{\FEmpiricalWidth}{0.59}
\newcommand{\AFullZero}{104}
\newcommand{\AFullFour}{153}
\newcommand{\AFullReads}{123}
\newcommand{\ATruncZero}{127}
\newcommand{\ATruncFour}{154}
\newcommand{\ATruncReads}{74}
\newcommand{\AFullFlipped}{56}
\newcommand{\ATruncFlipped}{24}
\newcommand{\CausalProny}{0.075}
\newcommand{\CausalPersistence}{0.166}
\newcommand{\CausalSingle}{0.197}
\newcommand{\CausalPower}{0.170}

\newcommand{\papertitle}{Revisiting Mechanical Hypotheses with Deformable RGB-D Maps}
\hypersetup{pdftitle={\papertitle}}
\begin{document}
\begin{frontmatter}
\title{Revisiting Mechanical Hypotheses with Deformable RGB-D Maps}
\author[uz]{Íñigo Cirauqui-Viloria\texorpdfstring{\corref{cor1}}{}}
\ead{icirauqui@gmail.com}
\cortext[cor1]{Corresponding author}
\affiliation[uz]{organization={Universidad de Zaragoza},
  addressline={Pedro Cerbuna 12}, city={Zaragoza}, postcode={50009}, country={Spain}}
\hypersetup{pdfauthor={Íñigo Cirauqui-Viloria}}

\begin{abstract}
When a robot observes an object deform under load, several mechanical
models can explain the visible motion. A softer region and a flexible
support, for example, can produce similar displacements while predicting
different responses to a new load. We develop a deformable map that
retains evidence for hypotheses proposed after capture, bounds their
likelihood comparison when only compressed displacements are available,
and checks their predictions against a new observation. In 288 simulated
color-and-depth (RGB-D) episodes on a surveyed rig with a reference
surface and characterized loads, a Gaussian nodal statistic reproduced
every full-archive decision without reopening historical displacement
files under a fixed observation operator and noise model. On the same
reserved pair, the prespecified predictive check in 16 directions reduced
inadequate declarations from 95 to 17 among 96 cases with compound
discrepancies and added 16 deferrals among 192 compatible cases. A
secondary replay using the full predictive residual gave 31 inadequate
declarations and 33 deferrals, compared with 17 and 25 under projection.
Separate physical tests evaluate individual components. The workflow
lets a map revisit a comparison and defer a declaration when the
candidate hypotheses predict the new observation poorly.
\end{abstract}
\end{frontmatter}

\section{Introduction}
A robot sees one side of a tube bend under load. The motion could come
from a softer region in the wall or a flexible support. Those
explanations can imply different motion under the next load, even when
they agree where the camera was looking. To revisit the comparison, the
robot needs its \emph{mechanical evidence}, meaning the registered
displacements, sampled surface locations, applied loads, and
measurement error model. It can then make a \emph{predictive check} by
using the earlier observations to predict a new measurement and
comparing that prediction with the acquired data. If neither
explanation predicts the new observation within the calibrated
tolerance, the robot defers its declaration.

The contribution is to link two decisions in the same mapping episode.
First, when a hypothesis is proposed after capture, the map uses stored
measurements to compare it with a candidate. A Gaussian sufficient
statistic gives the exact comparison under the fixed observation
operator. A map that retains projected observations and residual norms
instead uses a likelihood bound, including for a rival with unknown
strength shared across acquisitions. Second, the map tests predictions
on a reserved observation before declaring an explanation. A full
predictive residual provides a secondary comparator for the
mechanically structured projection on the same data.

\begin{figure}[p]
\centering
\begin{subfigure}{.95\linewidth}
\includegraphics[width=\linewidth]{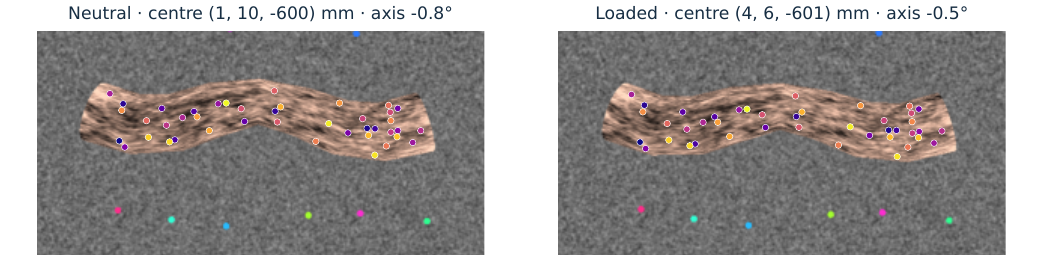}
\caption{Neutral and loaded images. Matching colors identify a subset of accepted tracks.}
\label{fig:system-images}
\end{subfigure}\par
\begin{subfigure}{.95\linewidth}
\includegraphics[width=\linewidth]{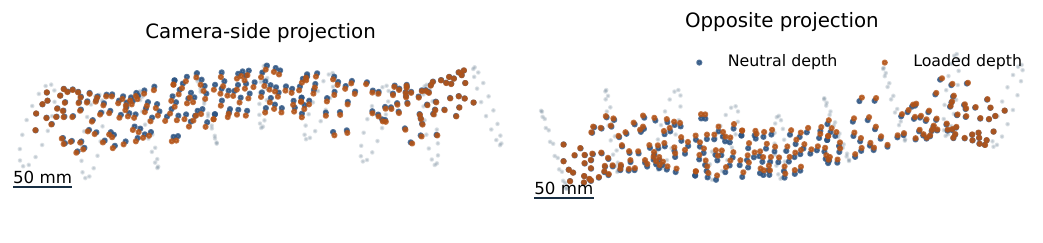}
\caption{Depth-lifted points in the rig frame. Faint survey nodes include regions without measured tracks.}
\label{fig:system-points}
\end{subfigure}\par
\begin{subfigure}{.95\linewidth}
\includegraphics[width=\linewidth]{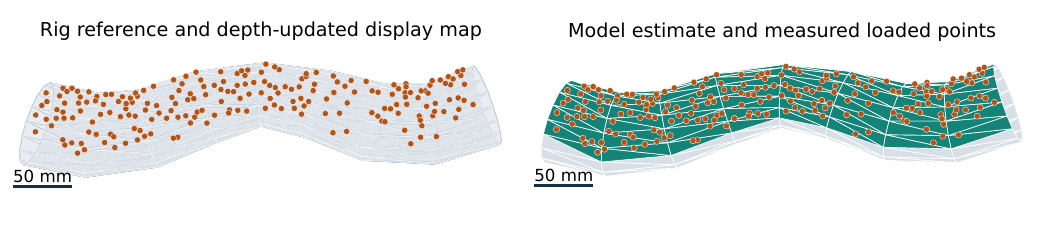}
\caption{Reference, depth-updated display map, and loaded estimate. Gold points are measured. Teal model faces have direct interpolation support. Grey faces lack full direct support.}
\label{fig:system-fit}
\end{subfigure}\par
\begin{subfigure}{.839\linewidth}
\includegraphics[width=\linewidth,trim=0 13pt 0 3pt,clip]{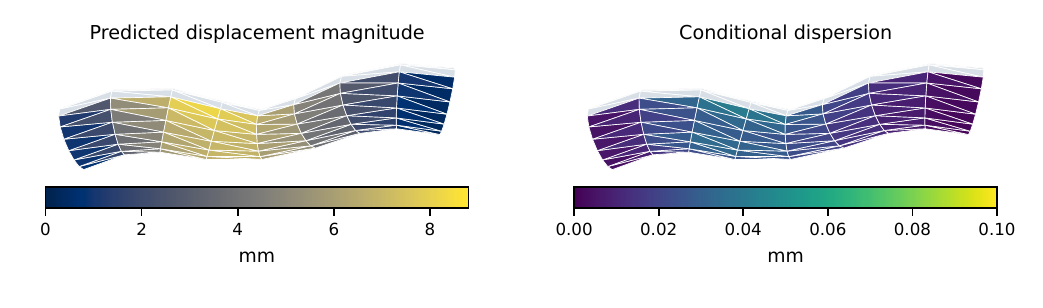}
\caption{Load 7 prediction and the norm of the conditional component standard deviations on the withheld sector.}
\label{fig:system-forecast}
\end{subfigure}\par
\begin{subfigure}{.839\linewidth}
\includegraphics[width=\linewidth,trim=0 13pt 0 3pt,clip]{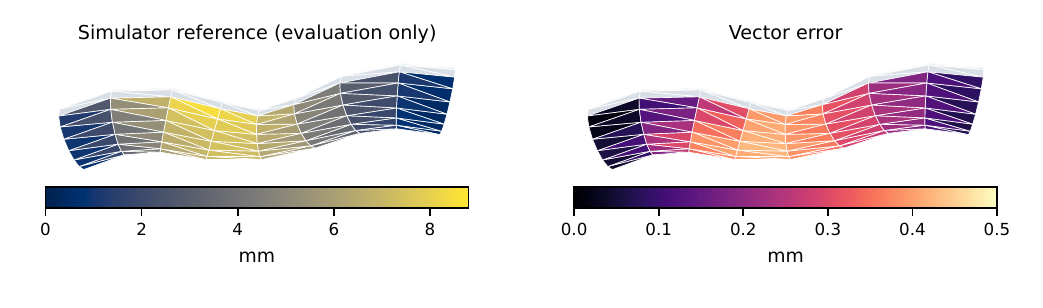}
\caption{Simulator reference for evaluation and vector error on the same sector.}
\label{fig:system-evaluation}
\end{subfigure}
\caption{Deformable RGB-D mapping in simulated episode \texttt{con-016}
from the 288-episode study. Panels (a)--(c) use the first historical pair
at station \(0^\circ\), rig load 11. Panel (a) gives the estimated camera
centres. The calibrated survey surface supplies the fixed inference
operator. An auxiliary display map uses the neutral depth tracks.
The optical-axis angle is in the rig's transverse plane.
Panels (d) and (e) show the forecasts after the reserved pair, colored
on the undeformed mesh. Grey there marks faces outside the evaluated
region. Displacements in panel (c) have scale \(\times 1\).}
\label{fig:problem}
\end{figure}

We evaluate the method with Mechanical~SLAM, our research platform
for RGB-D tracking, deformable mapping, and prediction under specified
loads. The simulated rig has characterized geometry and loads
(Fig.~\ref{fig:problem}). The tracking front end estimates camera pose
from the rig and lifts image correspondences into metric displacements. The mechanical model estimates the loaded surface
(Fig.~\ref{fig:problem}\subref{fig:system-fit}) and predicts motion under
a separate load (Fig.~\ref{fig:problem}\subref{fig:system-forecast}). The new observation tests
whether the candidate responses fitted to history are adequate on its
measured support. Measured force and displacement data test
constitutive transfer and time dependence in separate component
experiments. Active view and load selection is a secondary comparison.

\section{Related work}
\paragraph{Perception and mechanical prediction}
DynamicFusion reconstructs deforming surfaces, and DefSLAM and NR-SLAM estimate camera motion and deformable geometry from monocular scenes \citep{dynamicfusion,defslam,nrslam}. MORPH-DSLAM predicts internal response using a reduced continuum model with supplied geometry and material properties \citep{morph}. PhysTwin fits a dynamic spring--mass representation from sparse RGB-D videos \citep{phystwin}. The Physical SLAM preprint combines dynamic Gaussian reconstruction, localization against a static background, and spring--mass updates \citep{physicalslam2026}. Differentiable simulators and learned residual dynamics can broaden the response models recoverable from video \citep{pacnerf,physcore}. This motivates a question about reuse of earlier measurements. Which parts of the observation should the map retain for a future mechanical comparison?

\paragraph{Compression, model discrepancy, and sensing}
Full-field identification is sensitive to how displacement gradients are filtered, sampled, and weighted \citep{benazzouna,rouxhild,avril}. MOPED and score compression preserve local Fisher information under specified assumptions. MOPED-PC uses additional orthogonal directions to detect departures from an assumed response \citep{moped,scorecompression,mopedpc}. Our calculation bounds the full-data score for a specified response when its direction was unavailable at retention time. The bound also indicates which original records can resolve the comparison. In the same mapping episode, we test those hypotheses on a new observation. This separates the evidence for a relative preference from the evidence for model adequacy, since model discrepancy can confound material inference \citep{brynjarsdottir,yang2025}.

Active simultaneous localization and mapping (SLAM) values observations through their expected effect on map and pose uncertainty \citep{vallve}. Goal-oriented experimental design chooses measurements for a particular prediction, and sequential Bayesian design values choices that depend on outcomes \citep{attia2018,petra2016,huan,foster21a}. We use a terminal loss for declaring or deferring a mechanical hypothesis. Our secondary acquisition study uses a virtual image front end to compare contingent and fixed sensing, including a fixed schedule selected on separate specimens.

\section{Retaining observations and revisiting hypotheses}

\subsection{From image pairs to mechanical measurements}
The paired front end observes a neutral image and a loaded image with registered metric depth. It estimates the two camera poses from a surveyed rigid fixture and matches surface features by bidirectional optical flow. It lifts the matches to three dimensions and interpolates the neutral locations on a triangulated reference surface. Unloaded measurements also update a surface atlas through a bounded correction to this reference. A packet \(y\) contains one event's vector of displacement components. It carries a load identifier and scale, surface interpolation, and measurement uncertainty. A diagonal error term reflects track quality and density. Low-rank terms represent shared pose and depth errors within a packet. A prepared elastic model predicts displacement by interpolating the response to the specified load at the sampled surface points. Known force scale and metric geometry matter because scaling force and stiffness together can leave the predicted displacement unchanged.

The comparison replay uses previously registered packets. The virtual acquisition test generates each selected image pair, estimates its camera poses and correspondences, and updates the atlas and mechanical probabilities. It does not use the archival certificate as its policy. The native sequence tracker and viewer provide a separate demonstration. A forecast under a held-out load receives no loaded image from that load.

\paragraph{Implementation and reproducibility}
OpenAI Codex assisted with developing and checking the research code,
running computational experiments, and preparing numerical analysis and
plotting scripts. The reproducibility archives contain the code,
configurations, and inputs used to produce the numerical results.
The figures are rendered from retained data and native application captures.

\subsection{What the compact representation preserves}
Let \(\Sigma\) be the declared covariance of a packet, and choose a fixed whitening transform \(L\) with \(L\Sigma L\tr=I\). This expresses the observation \(z=Ly\) and a predicted mean \(\mu=Lu\) in units of their joint measurement noise. The matrix \(Q\) has orthonormal columns spanning the prepared means, including the nominal responses and quadratic material terms at the surveyed thickness choices. Store \(c=Q\tr z\), the observation coordinates in that space. If \(\mu\) belongs to the span of \(Q\), the squared residual is
\[
\|z-\mu\|^2=\|c-Q\tr\mu\|^2+\|r\|^2,\qquad r=(I-QQ\tr)z .
\]
The second term cancels when comparing likelihoods of two prepared responses. Retaining its magnitude also supports checks of absolute fit. The representation assumes the same whitening, surface interpolation, force convention, and reference used at retention.

\subsection{Certifying a later comparison}
\begin{figure}[tb]
\centering
\begin{subfigure}[t]{.495\linewidth}
\includegraphics[width=\linewidth]{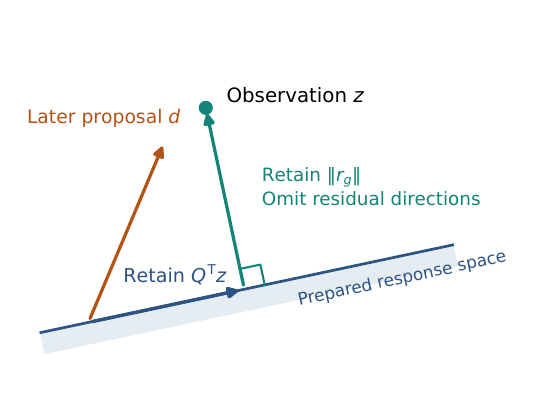}
\caption{Retained coordinates and block residual norm.}\label{fig:bounded-record}
\end{subfigure}\hfill
\begin{subfigure}[t]{.475\linewidth}
\includegraphics[width=\linewidth]{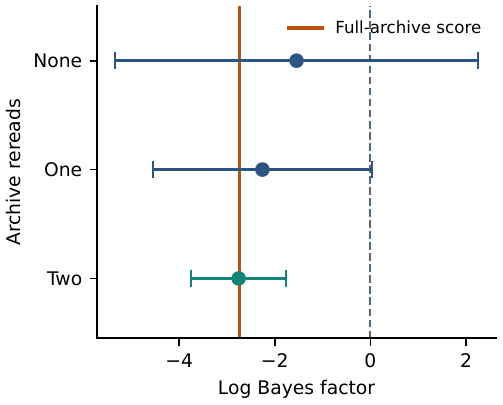}
\caption{Likelihood interval after selected rereads.}\label{fig:bounded-rereads}
\end{subfigure}
\caption{Bounded evidence for a late mechanical comparison. (a) One
whitened observation is split into prepared coordinates and residual
energy. (b) An archived trial with nonnegative uncertain strength.
The interval crosses zero with one reread and resolves the relative
comparison with two. The solid line is the full-archive Bayes factor.}
\label{fig:representation}
\end{figure}

A newly proposed response may have a component outside the prepared space (Fig.~\ref{fig:representation}). For mean responses \(\mu_a\) and \(\mu_b\), let \(d=\mu_a-\mu_b\) and \(v=(I-QQ\tr)d\). Their Gaussian log likelihood difference is
\begin{align}
\ell_a-\ell_b &= d\tr Qc-\tfrac12 d\tr(\mu_a+\mu_b)+r\tr v,\\
|r\tr v| &\leq \sum_g\|r_g\|\,\|v_g\|, \label{eq:bound}
\end{align}
where \(g\) partitions the whitened rows. The retained residual block norms \(\|r_g\|\) bound the omitted term, even when its direction is unknown. This gives an interval around the score determined from the stored coordinates. A comparison is certified if the entire interval lies to one side of the threshold. An interval containing the threshold leaves the comparison unresolved. It may be resolved by retrieving a full whitened displacement packet from a separate archive. The archive can be unavailable or too expensive to query.

For independent packets the score intervals add. With a fixed query and equal per-packet costs, removing the largest remaining radius first minimizes the remaining worst-case width in the linear score for any specified read budget. This does not establish optimal wall time or minimal realized reads. A new correspondence, observation support, or arbitrary covariance requires a new observation contract. The certificate concerns the stated likelihood comparison, with the specified mean responses and noise assumptions.

\subsection{One uncertain response strength across acquisitions}
Suppose the new mechanism has a known response direction under each load but its severity is unknown. For packet \(j\), compare a declared baseline \(b_j\) with \(b_j+\alpha d_j\), where the same amplitude \(\alpha\) scales all packets. The noise is conditionally independent between packets given \(\alpha\). Define \(T=\sum_j d_j\tr(z_j-b_j)\) and \(J=\sum_j\|d_j\|^2\). Then the log likelihood ratio for a given amplitude is \(\alpha T-\alpha^2J/2\). Adding \(J/2\) to the unit-amplitude score interval bounds \(T\), so the same retained record can answer a new amplitude query.

For a Gaussian prior \(\alpha\sim\mathcal N(m,s^2)\), integrating over amplitude gives the log Bayes factor
\[
\log B_{10}=-\tfrac12\log(1+s^2J)+\frac{s^2T^2+2mT-m^2J}{2(1+s^2J)} .
\]
The range is obtained by checking both endpoints of the interval for \(T\) and its quadratic vertex when applicable. If negative amplitudes would reverse a physically specified mechanism, a prior truncated at zero gives a monotone score whose range is found from the endpoints alone. The supplement derives both formulas. This models rank-one predictive covariance across packets. The proof still assumes fixed within-packet whitening and a specified baseline and response direction.

\subsection{Late comparisons on a fixed surface}
A map can also retain enough information for every mechanical response
that the existing surface operator can observe. Let \(P_j\) interpolate a nodal displacement
to the sampled points of packet \(j\), and let \(W_j\) be its fixed
whitening transform. Write \(B_j=W_jP_j\) and let \(z_j\) denote the
whitened observation. Retain \(b_j=B_j^\mathsf{T}z_j\) on the canonical
nodes touched by \(P_j\). For a declared nodal response \(u_j\), the
model-dependent log likelihood is
\[
  b_j^\mathsf{T}u_j - \tfrac12\lVert B_ju_j\rVert^2 .
\]
The data norm is common to relative likelihoods. Shared linear Gaussian
calibration variables can also be integrated using these scores and the
common operator. Appendix details show the reduction. The sufficient
scores are standard Gaussian linear statistics \citep{scorecompression};
here they provide an exact fixed-surface control for the bounded
representation. Neither a dense observation-space basis nor the archived
vector is needed at query time. This result applies to changes in the
nodal response with fixed support, transfer and whitening. The
bounded representation can cover response directions beyond its chosen
basis in the same whitened rows, with selective recovery when required.

We also test extending the prepared basis with a small number of
directions before the rival is revealed. These come from linearized
responses to a fixed lattice of smooth stiffness perturbations. We
project these responses onto the complement of the original basis
and retain leading directions alongside the residual block norms.
Keeping more directions trades map preparation and storage for
narrower intervals. These generic perturbations do not use a proposed
rival, in contrast with adding that rival directly to the basis.

\section{Testing hypotheses and choosing observations}

\subsection{Adequacy on an independent observation}
A large likelihood ratio can occur even when every compared model
predicts the next image poorly. We reserve one attainable RGB-D pair
to compare realized displacement with predictions conditioned only on
the historical map. Before the rival is specified, we form a dictionary
of displacement responses by linearizing the mechanics at the nominal
stiffness for 24 smooth perturbations on a fixed surface lattice. On the
accepted tracks of the reserved pair, we interpolate and whiten those
responses, remove their components in the prepared span of the nominal
mean and shared calibration directions, and take the leading left
singular vectors of the remainder. We append these to the prepared
basis and use its first \(k\) columns. The construction uses the sampled
support and the declared noise model. The late rival is used to score
its prediction in this basis.

Denote by \(e_h\) the projected prediction error under hypothesis \(h\)
and by \(V_h\) its predictive covariance, including shared calibration
uncertainty. The score is \(\min_h e_h^\mathsf{T}V_h^{-1}e_h/k\).
The full-residual check uses every whitened component and its
predictive covariance. Development selected the probe and \(k=16\)
for the confirmatory check. Scores above a split conformal cutoff
force deferral. Each check is calibrated separately within each
history and rival family on compatible specimens
\citep{lei2018conformal}. The observation is scored before assimilation.
All rules use the same likelihood for declaration, in which each
admitted factor enters once.

\subsection{Actions and the mechanical belief}
The virtual rig starts at the central station. Each action chooses a station (\(0^\circ\), \(+60^\circ\), or \(-60^\circ\)) and one of three characterized loads. It then acquires one neutral and one loaded image. Policies have two slots and \(60^\circ\) of cumulative travel, including the first move. No action can repeat within an episode. A failed observation still consumes its slot. The mechanical catalogue contains homogeneous clamping, either of two localized soft patches, and a compliant distal support. All four classes receive equal initial probability. Shared Gaussian nuisance variables represent uncertainty in force scale and thickness. Conditional on these variables, each new packet supplies a response and measurement covariance. Updating the mixture after the first reading propagates class probabilities and nuisance uncertainty into the second decision.

The terminal rule declares the class of highest probability at or above 0.75. A wrong declaration costs 1, a correct one costs 0, and abstention costs 0.25. The estimated terminal decision risk is therefore \(\min(1-\max_k p_k,0.25)\), with \(p_k\) the class probabilities after the measurements. Two-stage acquisition chooses the first action anticipating a change of second action after seeing its outcome. It recomputes the second choice using the measured first-packet support and posterior. The fixed comparator evaluates all feasible ordered pairs under the same model and loss, and freezes the winning pair before either outcome. We also compare greedy one-step loss minimization and uniform random selection. A separately calibrated policy chooses one fixed pair empirically using outcomes from 24 other specimens. The supplement details the conditional Gaussian calculation and integration.

\subsection{Adequacy and prediction checks}
An absolute check evaluates each class's predictive innovations after a measurement. For each policy we compare the minimum accumulated standardized innovation across classes with an empirically set cutoff from 48 calibration specimens. This tests fit on observed displacements. For forecast coverage, we instead score the prediction at withheld loads on the designated surface sector. We calibrate the maximum error across its displacement components, using separate specimens. The scaled band divides each absolute error by its predicted standard deviation with a 0.01 mm floor. The constant-width band uses the maximum unscaled absolute error. Evaluation records a hit only if every component lies in the nominal 90\% band. The compound setting combines support compliance with a shifted patch and unequal load-scale errors. These combinations lie outside the four-class catalogue.

\section{Evaluation}
Table~\ref{tab:cohorts} lists the simulated and measured cohorts.

\begin{table}[tb]
\centering\small
\caption{Primary populations and the measured controls. Intervals for simulated acquisition are paired over specimens. The measured studies reuse time points and, in the elastomer record, loading histories of a single specimen. The supplement reports separate reduced mechanical and pose controls.}
\label{tab:cohorts}
\begin{tabularx}{\linewidth}{@{}l r >{\raggedright\arraybackslash}X@{}}
\toprule
Test & Count & Evaluation unit and data \\
\midrule
Late evidence and predictive validation & 288 & Eight prior pairs per tube, 192 compatible and 96 compound specimens \\
Nominal likelihood retention & 64 & Held-out simulated tubes at common image tracks \\
Later model comparisons & 80 & Two proposals per retained tube, raw scores as reference \\
Two-action RGB-D selection & 120 & 96 catalogue and 24 compound tubes \\
Fixed design and forecast bands & 80 & 64 catalogue and 16 compound tubes with different geometries \\
Constitutive transfer & 1+18 & One measured T specimen and 18 tensile curves \\
Temporal response & 1 & Five measured force histories, stereo measurements on one \\
\bottomrule
\end{tabularx}
\end{table}

\subsection{Late comparisons and predictive validation}
\begin{figure}[!tbp]
\centering
\begin{subfigure}[t]{.485\linewidth}
\includegraphics[width=\linewidth]{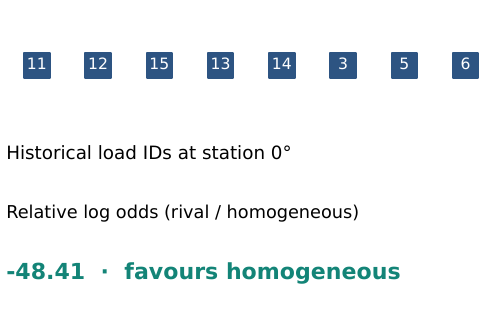}
\caption{Relative comparison from eight retained pairs.}\label{fig:decision-history}
\end{subfigure}\hfill
\begin{subfigure}[t]{.485\linewidth}
\includegraphics[width=\linewidth]{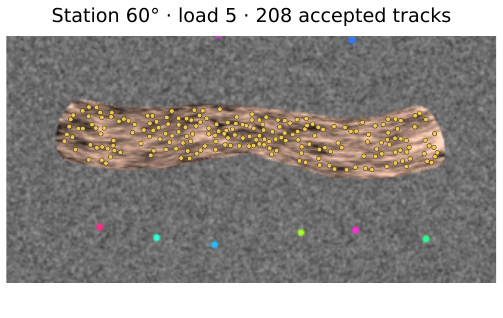}
\caption{Reserved side-station observation.}\label{fig:decision-measurement}
\end{subfigure}\par
\begin{subfigure}[t]{.485\linewidth}
\includegraphics[width=\linewidth]{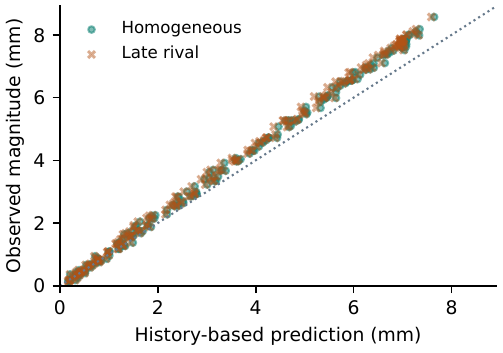}
\caption{Predicted and observed motion at corresponding tracks.}\label{fig:decision-fit}
\end{subfigure}\hfill
\begin{subfigure}[t]{.485\linewidth}
\includegraphics[width=\linewidth]{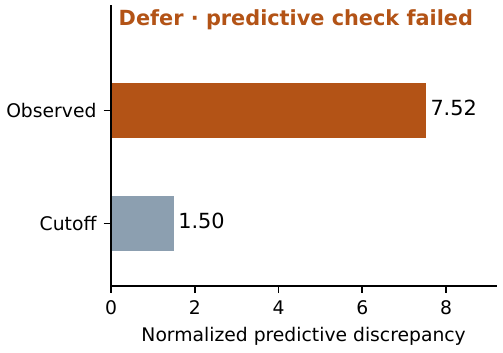}
\caption{Normalized check score and calibrated cutoff.}\label{fig:decision-score}
\end{subfigure}\par
\begin{subfigure}{\linewidth}
\includegraphics[width=\linewidth]{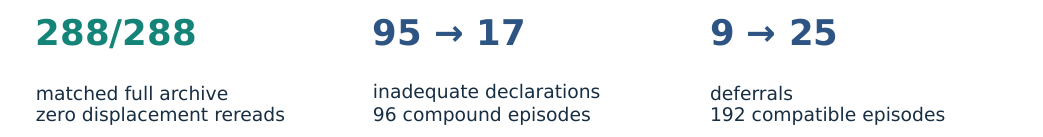}
\caption{Confirmation results with one additional pair per episode for the check.}\label{fig:decision-aggregate}
\end{subfigure}
\caption{Mechanical evidence and declaration in the compound simulated
episode \texttt{con-016}. The historical comparison favors the
homogeneous candidate. The scatter shows the magnitude of the
displacement at the 208 accepted tracks. The check uses projected
vector residuals and their covariance. Its score is the smaller
normalized discrepancy across the two candidates. The declaration is
deferred when this score exceeds the cutoff. In (e), both arms receive
the same reserved pair. Arrows compare the decision without and with
the predictive check.}
\label{fig:canonical-adequacy-results}
\end{figure}

We evaluated two eight-pair histories in 288 new simulated RGB-D
episodes. The three late families represent regional softening,
distributed softening, or compliant support with a material change.
The exact nodal statistic reproduced all 288 full-archive decisions
without opening the historical displacement files
(Fig.~\ref{fig:canonical-adequacy-results}\subref{fig:decision-aggregate}). Its maximum absolute
deviation from the raw posterior log odds was \(3.15\times10^{-11}\).

The median uncompressed packet archive occupied 40.9 kB per specimen,
compared with 13.0 kB for the serialized nodal scores. The shared dense
transfer and whitening occupied 2.32 MB. In the single-core benchmark
with matched preprocessing, median latency for the exact statistic and
raw scan was similar with both inputs in memory (1.50 and 1.43 ms)
and with both files cold and verified nonresident (2.40 and 2.37 ms).
With scores already in memory and the raw archive cold, the respective
medians were 1.50 and 2.37 ms. Preparing the scores cost a further
0.36 ms once. The benchmark includes applying the shared observation
operator. The common mechanical solve is outside the timed query.

In the bounded representation, four directions selected in development
avoided 37.5\% of historical read bytes among the 192 compatible cases,
compared with 21.6\% for the original basis. Across all 288 episodes,
the corresponding rates were 47.3\% (95\% paired interval 44.6--50.0\%)
and 30.0\% (27.9--32.0\%). Rates are means of per-specimen fractions
relative to opening the full archive. The four-direction representation
used 1.09 kB of scores and norms, plus 0.360 MB with cached dense bases.
All 5631 tested intervals enclosed the raw score. All 1757 certified
terminal states matched its three-way decision.

The confirmatory check and the ungated rule each received one reserved
pair and used the same likelihood. The prespecified check in 16 directions
reduced inadequate declarations from 95 to 17 of 96 compound cases
(Fig.~\ref{fig:canonical-adequacy-results}\subref{fig:decision-aggregate}),
a reduction of 81.3 percentage points (paired 95\% interval 74.0--87.5).
Deferrals rose from 9 to 25 on 192 compatible cases, an increase of
8.3 percentage points (4.7--12.5). All 16 additional deferrals would
otherwise have been correct declarations. The prespecified criteria
were met for the tested view, load, and discrepancies.

In a secondary replay with the same pairs, the full-residual check
gave 31 inadequate declarations and 33 compatible deferrals. The
16-direction check gave 14 fewer inadequate declarations
(\(-14.6\) percentage points, paired 95\% interval
\([-21.9,-7.3]\)). The compatible deferral difference was
\(-4.2\) percentage points (\([-8.9,0.5]\)).
The supplement reports the exploratory checks with 4 and 8 directions.
In \texttt{con-016}, the relative comparison favors the homogeneous
candidate, while the reserved observation exceeds the predictive cutoff
(Fig.~\ref{fig:canonical-adequacy-results}\subref{fig:decision-score}).
The figure distinguishes the predicted and measured displacements on
the tracks from the statistical check applied to their residuals.

\subsection{How much mechanical evidence survives compression?}
On the 64 held-out tubes, the median packet contained 624 displacement components and 45 sufficient coordinates. Compact and dense material fits differed by less than \(3.4\times10^{-5}\) log-modulus units. Their mean absolute error in the affected material was 0.119 log-modulus units and their hidden material-effect error was 41.9\%. Projection reduced displacement root-mean-square error (RMS) from 0.268 to 0.101 mm at common tracks. A matched disjoint averaging control gave 0.124 log-modulus error and 43.2\% material-effect error. This comparison holds pose and correspondences fixed. Additional geometry corrections and their adverse material results appear in the supplement.

In the 80-tube replay, a four-read budget certified 158 of 160 fixed-amplitude signs with 46 total rereads. Without rereads it certified 139. With all reads allowed and sign-based early stopping, 48 reads resolved all comparisons, versus 960 comparison-packets in full scans. The projected centers alone happened to have the correct signs across this bank. At two reads, radius ordering certified 153 using 33 reads and nominal sensitivity ordering certified 152 using the same count. Chronological ordering certified 148 using 39 reads with the same stopping rule.

\begin{figure}[!tbp]
\centering
\begin{subfigure}[t]{.30\linewidth}
\includegraphics[width=\linewidth]{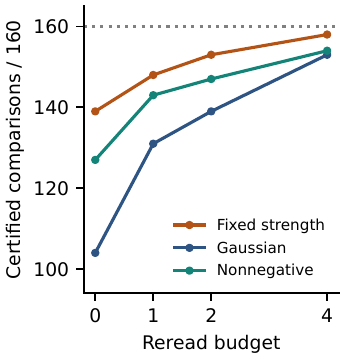}
\caption{Archive replay.}\label{fig:control-compression}
\end{subfigure}\hfill
\begin{subfigure}[t]{.37\linewidth}
\includegraphics[width=\linewidth]{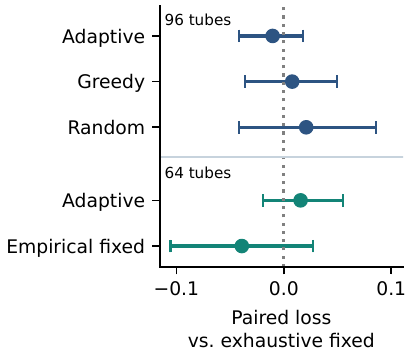}
\caption{Acquisition comparisons.}\label{fig:control-acquisition}
\end{subfigure}\hfill
\begin{subfigure}[t]{.30\linewidth}
\includegraphics[width=\linewidth]{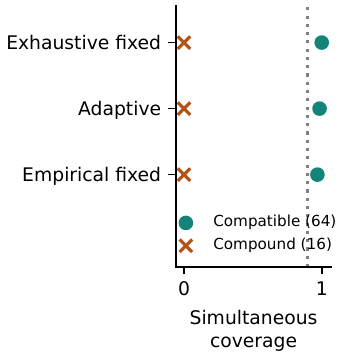}
\caption{Forecast coverage.}\label{fig:control-coverage}
\end{subfigure}
\caption{Separate controls. (a) Certified comparisons among 160 proposals
using fixed, Gaussian, or nonnegative random strength. (b) Paired change
in decision loss relative to exhaustive fixed acquisition in the 96- and
64-specimen compatible populations. Whiskers are 95\% paired bootstrap
intervals. (c) Simultaneous scaled-band coverage for the 64 compatible
and 16 compound specimens in the follow-up. The dashed line is nominal 90\%.}
\label{fig:results}
\end{figure}

For uncertain amplitude, a Gaussian prior certified \AFullZero{}/160 with no reads and \AFullFour{}/160 with at most four, using \AFullReads{} reads. Restricting the same prior to nonnegative amplitudes yielded \ATruncZero{}/160 with no reads and \ATruncFour{}/160 with at most four, using \ATruncReads{} reads (Fig.~\ref{fig:results}\subref{fig:control-compression}). All certified signs agreed with the corresponding full-archive score. The Gaussian and nonnegative priors changed \AFullFlipped{} and \ATruncFlipped{} choices respectively relative to fixed strength. Thus the physical interpretation of the prior affects the score itself. Under the nonnegative prior, static sensitivity certified the same number at four reads and used 75 rather than 74.

Compact observations occupied 0.204 MB versus 2.23 MB of original displacement data. Cached operators occupied 122.5 MB. Median in-memory center scoring took 13.7~\(\mu\)s from compact packets and 17.7~\(\mu\)s from raw data. A file-backed raw scan with a warm operating-system cache took 290~\(\mu\)s. Median basis and covariance preparation took 88.1 ms per specimen, and query-specific preparation took 0.99 ms. The measurement payload savings help when operators can be reconstructed or amortized. In that replay, cold file access and total map-memory savings were unmeasured.

\subsection{Does a contingent second view and load improve decisions?}
In Fig.~\ref{fig:results}\subref{fig:control-acquisition}, on 96 catalogue tubes, two-stage acquisition had mean decision loss \RAdaptive{} versus \RFixed{} for the exhaustive fixed pair. The paired change was \(\RDelta\) (95\% interval \([\RDeltaLo,\RDeltaHi]\)), missing the prespecified 15\% reduction. Each left 21 specimens unresolved. The adaptive and fixed policies made \RAdaptiveWrong{} and \RFixedWrong{} wrong declarations, respectively. Greedy and random selection gave \RGreedy{} and \RRandom{}. Withheld-load RMS was 0.077 mm for both two-stage and fixed selection. Their predicted planning risks differed little (\PriorAdaptive{} versus \PriorFixed{}).

On 64 further catalogue tubes, the losses were \FAdaptive{} for adaptive, \FFixed{} for exhaustive fixed, and \FEmpirical{} for empirical fixed. The paired adaptive-minus-exhaustive change was 0.016 (95\% interval \([-0.020,0.055]\)). The empirical-fixed-minus-exhaustive change was \(-0.039\) (\([-0.105,0.027]\)). A retrospective evaluator found at least one correctly declaring pair for each specimen by inspecting all admissible outcomes and the true labels. This establishes that informative pairs exist in the bank. It leaves open whether first-pair evidence can reliably identify them. A logged example of alternative acquisitions with the same declaration is shown in the supplement.

Paired comparisons also tested the value of choosing an extra observation.
On compatible specimens the predictive-check policy had loss 0.116,
compared with 0.087 for the full archive followed by guided acquisition
after deferral, and 0.105 for the empirical fixed projected policy.
It always used its reserved pair, while full archive followed by guided
acquisition requested one on six of 192 compatible tubes. The
held-out errors were 0.0475, 0.0481 and 0.0466 mm, respectively.
Neither comparison met the predeclared requirement for a meaningful
acquisition improvement. The new observation provides a test of fit
at an explicit decision and sensing cost.

\subsection{Can the system recognize inadequate models and calibrate its forecasts?}
\begin{figure}[!tbp]
\centering
\begin{subfigure}{.95\linewidth}
\includegraphics[width=\linewidth]{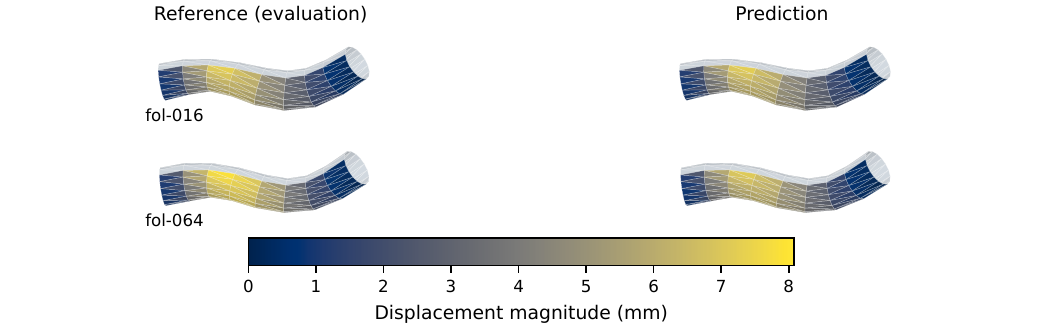}
\caption{Simulator reference and prediction on a common displacement scale.}\label{fig:field-values}
\end{subfigure}\par
\begin{subfigure}{.95\linewidth}
\includegraphics[width=\linewidth]{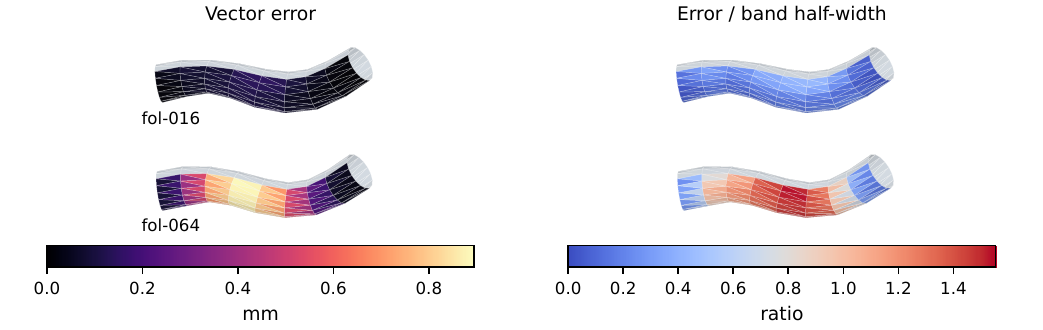}
\caption{Vector error and the largest component error relative to the calibrated band half-width.}\label{fig:field-error}
\end{subfigure}
\caption{Forecasts under the first withheld load from the separate
64-compatible and 16-compound follow-up. The examples are \texttt{fol-016},
the first soft-patch-A specimen covered by the scaled band, and
\texttt{fol-064}, the first compound specimen with a declaration and a
failed band. The colored sector is hidden evaluation support. Grey is
outside the analysis. The fields are shown on the reference mesh. An
error-to-band ratio above one marks an uncovered component.}
\label{fig:fields}
\end{figure}

The independent adequacy cutoff flagged \RAdaptiveRejectCompound{}/24 compound cases and \RAdaptiveRejectKnown{}/96 catalogue cases for two-stage acquisition. It flagged \RFixedRejectCompound{}/24 and \RFixedRejectKnown{}/96 for the fixed pair. In the same experiment, uncalibrated Gaussian moment intervals covered about \RAdaptiveCoverage\% and \RFixedCoverage\% of components respectively. On the further 64 catalogue tubes, none had simultaneous coverage before calibration. With scaling, adaptive, exhaustive fixed and empirical fixed policies covered \FAdaptiveBand{}, \FFixedBand{}, and \FEmpiricalBand{} of 64 at median specimen-average widths of \FAdaptiveWidth{}, \FFixedWidth{}, and \FEmpiricalWidth{} mm. Both calibrated bands missed all 16 compound cases for all three policies. Figure~\ref{fig:fields}\subref{fig:field-error} shows how an error localized in one region can invalidate a simultaneous forecast even when much of the displacement is visually plausible.

\subsection{Separate mechanics checks}
The reduced beam control gave a benefit from adaptive selection under a matched sensing model, and joint reference and pose estimation improved the beam forecast. Support shear reduced mechanical interval coverage. In moving-camera RGB-D replay, fixed and updating mechanics each recovered 164 of 192 requested outage poses within 10 mm, versus 149 with motion alone. Full controls, including the adverse findings, are reported in the supplement.

The polyurethane data use measured force and processed digital image correlation (DIC) on a T-shaped specimen, with transfer tested on 18 tensile curves \citep{nowak,tps}. Allowing signed constitutive coefficients improved held-frame force RMS conditional on measured displacement (10.31 to 1.41 N) while increasing independent tensile stress error (0.161 to 0.212 MPa). Repeated elastomer holds tested a different limitation \citep{nistlce,nistlcedata}. On three held histories of one specimen, a two-term relaxation model gave \CausalProny{} N mean force RMS over 120--3600 s, versus \CausalPersistence{} N for persistence. The stereo strain field evolved during a separate hold at nearly constant crosshead displacement. These component studies test the importance of model form, transfer and temporal state.

\section{Discussion}
Agreement with the full archive validates the mathematical comparison
under a fixed mapping from surface nodes to observations and the
declared noise model. It permits exactly the same likelihood decisions
from the retained nodal scores. The agreement alone leaves open whether
either declared hypothesis predicts new evidence. Changes in the
surface support, correspondence operator, or whitening require a new
observation model. The bounded representation offers selective rereads
for comparisons beyond a prepared response space.

A reserved pair adds an observed response that did not enter the
historical fit. The adequacy test used one new RGB-D pair per episode.
The same pair went to the ungated control. Seventeen of 96 compound
cases still yielded an inadequate declaration, and 16 otherwise
correct declarations became deferrals among 192 compatible cases.
The cutoff was calibrated on separate compatible specimens within
each history and rival-family stratum. Its calibration applies to
compatible specimens exchangeable within those strata. Rejection under
other kinds of discrepancy remains an empirical question. With one
pair and the same calibration procedure, the secondary comparison
shows that the directions used for scoring affected detection in the
tested compound cases. The replay leaves the operating dimension at
the prespecified 16.

The exact statistic spared reads of historical displacements. Its
serialized data occupied less space than the observed displacement
vectors, and the observation operator and covariance still contributed
to storage. Similar latencies under matched storage show that the
benefit is mainly in access and retained payload. The separate active
view and load comparisons did not establish a reliable decision or
forecast advantage over strong controls. The physical tests address
individual constitutive and temporal assumptions. Validation of
physical sensing and actuation would require independently measured
loads and hidden responses.

\section{Conclusion}
Under a fixed surface and noise operator, a deformable RGB-D map
supported later mechanical comparisons without rereading the
historical displacements. A reserved observation reduced declarations
of inadequate models for the compound discrepancies tested in the
simulated rig, with an explicit deferral cost on compatible specimens.
The experiment establishes predictive checking in that rig. Active
selection and physical actuation remain open beyond the separate
controls reported here.

\section*{Data and code availability}
\href{https://github.com/icirauqui/mechanical-slam/releases/tag/v0.1.0}{Mechanical SLAM v0.1.0} provides the tagged software and two synthetic viewer replays.
The 288-episode validation used commit \texttt{7e70517}, and the release includes
the viewer from commit \texttt{e05b012}. The complete reproducibility
companion (v1.1.0) is available on Hugging Face \citep{mechanicalevidencev11}.
It contains the original studies, the frozen protocol, code, and records
for all 288 simulated RGB-D episodes, the full-residual and projection
sensitivity analysis, and the replay cases and scripts for regenerating
the article figures. The original physical validation inputs are available from the referenced Zenodo and NIST records \citep{tps,nistlcedata}.

\section*{Use of generative AI}
The author used OpenAI Codex to assist with manuscript revision and
computational experiments, and to review and occasionally extend the
author\textquoteright{}s research code. The author reviewed and edited the resulting
material, verified the reported results, and takes full responsibility for
the content of this article.

\clearpage
\phantomsection
\section*{Supplementary material}
\appendix
\setcounter{figure}{0}
\setcounter{table}{0}
\renewcommand{\thesection}{S\arabic{section}}
\renewcommand{\thefigure}{S\arabic{figure}}
\renewcommand{\thetable}{S\arabic{table}}
\renewcommand{\theHfigure}{supp.\arabic{figure}}
\renewcommand{\theHtable}{supp.\arabic{table}}
\newcommand{\adequacysensitivityrows}{%
No check & 95 & 9 & $+66.7\,[+57.3, +76.0]$ & $-12.5\,[-17.2, -8.3]$ \\
Full residual & 31 & 33 & -- & -- \\
4 directions (exploratory) & 10 & 22 & $-21.9\,[-30.2, -13.5]$ & $-5.7\,[-10.4, -1.6]$ \\
8 directions (exploratory) & 20 & 17 & $-11.5\,[-18.8, -4.2]$ & $-8.3\,[-13.0, -3.6]$ \\
16 directions (prespecified) & 17 & 25 & $-14.6\,[-21.9, -7.3]$ & $-4.2\,[-8.9, +0.5]$ \\
}

\noindent This supplement derives the late likelihood bounds, specifies the policy and calibration controls, reports the separate mechanics evaluations, and documents the native replay.

\section{Likelihood and model revision}

MOPED-PC provides a related motivation for retaining orthogonal directions \citep{mopedpc}. Let a fixed observation contract whiten each packet using the declared covariance, including the within-packet shared visual modes. The likelihood is \(-\tfrac12\|z-\mu\|^2\) plus terms independent of the compared means. Expanding the square gives \(d\tr z-\tfrac12d\tr(a+b)\) for \(d=a-b\). Orthogonality yields
\[
d\tr z=(Q\tr d)\tr(Q\tr z)+[(I-QQ\tr)d]\tr[(I-QQ\tr)z].
\]
For one residual group, the omitted inner product spans the full interval \([-\|v\|\|r\|,\|v\|\|r\|]\) at its endpoints by setting the unknown residual parallel or antiparallel to \(v\). This proof yields tight endpoints when the complement has nonzero dimension. For a partition, Cauchy--Schwarz is applied to each group. Its endpoints can overestimate the uncertainty when membership in the same orthogonal complement constrains the group directions. Pythagoras recovers diagnostic residual energy \(\sum_g\rho_g^2\) under all nominal states. No information about the sign of an arbitrary new residual component can be deduced from its norm alone. In particular, two antipodal residuals have identical compact records and different scores against an alternative aligned with either one.

The interval bounds the log likelihood ratio at a fixed mean pair using the same covariance. Known prior log odds and a decision threshold shift the center and decision rule. For independent packets, rereading packet \(j\) removes its interval radius exactly and leaves others unchanged. A greedy ordering that removes the largest radii minimizes residual width for a fixed equal-cost count. A strict stopping decision can happen earlier. A missing archive read counts against the acquisition budget. Joint whitening can handle a known correlated covariance before compression. A later change of whitening generally requires the original measurements. For a finite family of fixed alternatives, archived data can also be pre-augmented with their exact projected directions. The bound is intended for later comparison without preparing all alternate score axes.

\subsection{Shared amplitude across acquisitions}

For a baseline \(b\) and stacked unit response \(d\), the conditional density ratio is
\(\exp(\alpha T-\alpha^2J/2)\) with \(T=d\tr(z-b)\) and \(J=d\tr d\).
If \(\alpha\sim\mathcal N(m,s^2)\), completing the square gives a conditional
amplitude mean \((m+s^2T)/(1+s^2J)\) and variance \(s^2/(1+s^2J)\). Dividing the
predictive density by the baseline produces the main-text Gaussian expression.
A prior restricted to nonnegative amplitudes changes the log ratio by
\[
\log\Phi\!\left(\frac{m+s^2T}{s\sqrt{1+s^2J}}\right)-\log\Phi(m/s).
\]
The derivative of the log predictive ratio with respect to \(T\) is the posterior
mean of \(\alpha\). It is positive for the restricted continuous prior. Thus the
two endpoints of the retained interval on \(T\) suffice. For the unrestricted
prior the vertex is at \(-m/s^2\), in addition to the endpoint checks. For \(s=0\)
the score is the fixed-amplitude ratio. Largest-radius ordering minimizes the
remaining worst-case interval width in \(T\), which does not by itself establish
an optimum for the transformed factor or realized stopping cost.

The raw reference uses the eigenvector \(d/\|d\|\) of the rank-one perturbation
\(I+s^2dd\tr\). Off-axis terms cancel. A dense Gaussian test and independent
one-dimensional quadrature check the unrestricted and restricted factors.
The implementation also checks the retained basis and partition identity
before comparing two packets. Its center applies the small correction
\(c\tr(2I-Q\tr Q)(Q\tr d)\), equal to the orthogonal projection term in exact
arithmetic. This removes the algebraic error from using a numerically
near-orthonormal basis. The numerical validation checks the exact-arithmetic
bounds to an absolute tolerance of \(10^{-9}\).

The Gaussian prior is parametrized by location one and standard deviation
0.35 before truncation. Both variants were compared on the same 160 exposed
model proposals. A budget of four reads certified \AFullFour{} comparisons
with \AFullReads{} reads in the Gaussian case and \ATruncFour{} with
\ATruncReads{} reads in the nonnegative case. The rates describe conditional
score computation. Specimen-level support or material truth was unnecessary
for determining reference likelihoods. The scores require a declared baseline
and rival field. A compact packet carries neither the full set of alternative
mechanics nor the original pixels.

\begin{table}[htbp]
\centering\small
\caption{Revision on 160 declared comparisons. Numbers count proposals resolved at the fixed zero log likelihood-ratio threshold. Reread totals count actual issued requests before the threshold becomes certifiable. Both full-prefix controls and the matched stopping controls are shown.}
\begin{tabular}{@{}lrrr@{}}
\toprule
Method & Budget & Resolved & Reads\\
\midrule
One residual norm &0&139&0\\
Eight residual norms &0&139&0\\
Eight norms, certificate stop &2&153&33\\
Eight norms, nominal sensitivity &2&152&320\\
Eight norms, chronological &2&148&320\\
Eight norms, nominal sensitivity with stop &2&152&33\\
Eight norms, chronological with stop &2&148&39\\
Eight norms, certificate stop &4&158&46\\
Eight norms, certificate stop &8&160&48\\
\bottomrule
\end{tabular}
\end{table}

The per-specimen median timings were 0.385 ms to build both compact layouts, 0.988 ms to prepare repeated queries, and 1.59 ms to write the whitened archive. Taking the median in-memory times as a planning approximation, median preparation plus compact and query costs of about 89.5 ms would require approximately 22,000 repeated comparisons to amortize at a 4.0\,\(\mu\)s saving. If the mechanics solver already keeps the basis, the marginal compression-plus-query cost corresponds to roughly 340 repeats. For a cached filesystem scan versus fully decided compact queries, the corresponding rough counts are 324 and 5. These are quotients of reported medians, with an initially prepared raw-whitening baseline and no storage seek guarantee. Once a comparison reads a file, its real access is measured separately. The cache footprint includes stored matrices but omits Python object overhead and is distinct from serialized operator storage. The small scope and timing dependence make full raw or dual-stream retention preferable for arbitrary model exploration.

\section{Joint conditioning and acquisition controls}

Write the prior covariance of the retained joint state as \(C=RR\tr\). For conditional independent measurement errors with standard deviations \(D\), define \(A=D^{-1}HR\), \(r=D^{-1}(y-H\bar x)\), and \(K=I+A\tr A\). The precision of the whitened state is \(K\). The mean increment is \(RK^{-1}A\tr r\) and updated covariance is \(RK^{-1}R\tr\). Conditional likelihood score uses the residual at the posterior optimum, its prior penalty and the determinant of \(K\). The previous pose is integrated by propagating its Gaussian mean, covariance, and cross-covariance under a random walk. Algebraically this matches block elimination in the corresponding batch system. We check both the posterior and the predictive likelihood in automated tests.

On the beam, deflection at \(x\) owing to a transverse force applied at \(a\) is proportional to
\[
 \int_0^{\min(x,a)}(x-s)(a-s)c(s)\,ds
  +\kappa ax+\eta\min(x,a).
\]
Here \(c(s)\) is compliance, \(\kappa\) root rotational compliance and \(\eta\) a shear term. Refined quadrature generates truth and the estimator evaluates piecewise polynomial integrals. The nodal camera perturbations are a normal displacement and a tip-scaled slope. Free pose translation and reference offset can be confounded, and an uninstrumented root rotation at one load can be confounded with camera slope. Independent neutral/gauge measurements, variable calibrated loads and intermittent static anchors address those ambiguities in the evaluated regime.

The 96-sequence inference confirmation crossed compatible, shifted-inclusion and shear truth. Each 96-step sequence used common noise draws and rigid data for all methods. Reported coverage averages repeated frames within specimen before bootstrapping across specimens. In the separate 192-specimen representation study, a 0.90 posterior threshold did not authorize any more detailed point estimate. Full and averaged predictions improved over coarse, while their overall difference was inconclusive. Conditional prediction should not be interpreted as resolved material-map detail.

For the two-action decision study, 15 calibrated location--load pairs and one independently measured root-rotation action were available. Repeat observations are independent conditional on the state and count as separate actions. A risk for each first-action outcome integrates the best subsequent action. A fixed design minimizes exactly the same risk over all ordered pairs, using the same quadrature. Greedy information minimizes uncertainty over the discrete latent ensemble, including amplitude, without using the terminal asymmetric cost. No method other than the optimistic retrospective comparator sees unselected measurements. In the matched cohort, the paired result passed the 15\% relative effect gate at the point estimate. The support-shear transfer remained inconclusive. These are model-discrimination experiments in a controlled scalar sensing problem. Physical motion, cost of mechanical interventions and end-to-end RGB-D image availability are assessed separately by the rendered experiment in the main article.

\section{Finite-strain physical audit}

\subsection{Kinematics, equilibrium and admissible stress}

Following the published T-specimen kinematics \citep{nowak,tps}, we reflect the vertical image coordinate in the position and displacements and convert positions and displacements to millimetres before differentiating. Let \(F\) be the in-plane deformation gradient and \(J_2=\det F\). Incompressibility sets thickness stretch to \(J_2^{-1}\). Plane stress eliminates pressure at the free thickness surfaces. The coefficients of the in-plane first Piola stress are
\[
 P_1=2(B-J_2^{-2}I)F^{-\mathsf T},\qquad
 P_2=2(J_2^2I-B^{-1})F^{-\mathsf T},\qquad B=FF\tr.
\]
Multiplying \(C_1 P_1+C_2 P_2\) by the virtual deformation gradient and integrating over the reference surface with thickness 2.3 mm gives work in force units for a unit virtual displacement. Work in the experiment is set by the vertical resultant. The horizontal virtual displacement vanishes at the upper grip and the entire perturbation vanishes at the lower one. Different hypotheses for the visible grip edge shift the clamped trace by 15 or 30 pixels as a sensitivity test. The physical archive contains an internal DIC lattice, so equality of the observed trace and true grip edge is an approximation. The explicit primary fields use top-edge unit lifts and compact interior fields. The alternative nodal integration uses piecewise-linear gradients averaged over clipped regular-grid Voronoi cells and a harmonic trace lift. A stochastic reconstruction of the construction principle uses smooth random control fields and enforces the same essential traces.

For an incompressible Mooney--Rivlin energy \(W=C_1(I_1-3)+C_2(I_2-3)\), one can take a rank-one direction \(H=an\tr\) with \(a\tr F^{-\mathsf T}n=0\). Along this deformation the determinant is constant and the cofactor is affine. Up to a factor of two, the rank-one Hessian is therefore
\[
C_1\|H\|_F^2+C_2\|D\operatorname{cof}(F)[H]\|_F^2 .
\]
For unit \(a,n\), set \(b=F^{-1}a/\|F^{-1}a\|\), so \(b\perp n\), and choose \(t\) to complete the orthonormal frame. The squared cofactor derivative norm has value \(\|F^{-\mathsf T} n\|^2/\|F b\|^2\). This is the squared area of \((Fb,Ft)\) divided by \(\|Fb\|^2\). Equivalently it is \(\min_s \|F(t+s b)\|^2\), which lies between the smallest and largest squared principal stretches. The endpoints can be attained on principal frames. Hence positivity of \(C_1+C_2\lambda^2\) for both endpoints suffices on a box of allowable principal stretches. We imposed a 0.05 MPa margin on \([0.70,1.40]\) and checked the uniaxial tangent on a fixed grid as an additional constraint. Published signed coefficients need not satisfy this box. Extremal measured raw stretches of 0.666 and 1.720 show why a global law may require more evidence. Physical tension predictions use \(\lambda=1+\varepsilon\) and \(\sigma=2[C_1(\lambda^2-\lambda^{-1})+C_2(\lambda-\lambda^{-2})]\).

\subsection{Transfer and limitations}

\begin{table}[htbp]
\centering\small
\caption{Retrospective physical transfer under matched T-only refits. Force is conditional on measured later displacements, while stress transfers to separate tensile specimens. The published parameters saw the original T experiment.}
\begin{tabular}{@{}lrrrr@{}}
\toprule
Method&\(C_1\) or \(C_{10}\)&\(C_2\) or \(C_{20}\)&Force RMS (N)&Stress RMS (MPa)\\
\midrule
Published Mooney--Rivlin & $-5.023$ & $9.103$ & -- & 0.088\\
Raw, nonnegative &0.000&3.121&10.31&0.161\\
Raw, signed least squares & $-6.110$ & 9.816 &1.41&0.212\\
Raw, finite-domain constrained & $-3.197$ & 6.627 & 5.70&0.174\\
Raw, finite-domain robust & $-3.199$ & 6.632 & 5.74&0.173\\
Broadly smoothed, signed & $-7.631$ & 11.333 & 1.04&0.318\\
Nodal, signed & $-9.592$ & 14.508 & 0.91&0.240\\
Raw, two-term Yeoh &2.871&$-0.207$&12.90&0.169\\
Nodal random fields, raw signed &$-2.341$&6.614&4.89&0.358\\
\bottomrule
\end{tabular}
\end{table}

The force and transfer endpoints disagree. Allowing signed coefficients and changing the observation quadrature substantially improve the former with no consistent gain on the latter. The material-fit admissibility, covariance over displacement gradient estimates, possible grip-edge uncertainty and near-collinearity of stress modes cannot be disentangled using one T loading protocol. The study audits all 18 archived tensile curves and three groups. The aggregate is a mean of per-curve RMS values, not an assumption of 486 independent strain samples. Broader smoothing degraded constitutive transfer for the investigated signed and nonnegative families. Congruent QR compresses linear work equations after the nonlinear strain transformation and says nothing about statistical sufficiency of the original image pixels.

\section{External time-dependent component and reporting boundaries}

The public stereo-DIC sequence \citep{nistlce,nistlcedata} uses a separate stage-to-physical-time table. The embedded ordinal is not elapsed test time. The considered common material sites have intersection error below 0.2 mm at all mapped stages. We report the difference of mean axial displacements of the upper and lower reference quartiles divided by their reference separation and the interquartile range of local axial strain. Force values used for fit and evaluation are time-window averages. Training decays are selected from the first two complete histories of the same specimen, then only 0--60 s of each of three later histories is available for fitting amplitudes. The two selected scales and all three later errors are preserved with the predictions. These data support a test of temporal mechanics under an observed deformation field, without independent spatial constitutive labels. This component does not address camera localization or controlled stiffness heterogeneity.

\section{Native application and numerical reproduction}

\begin{figure}[tb]
\centering\includegraphics[width=\linewidth]{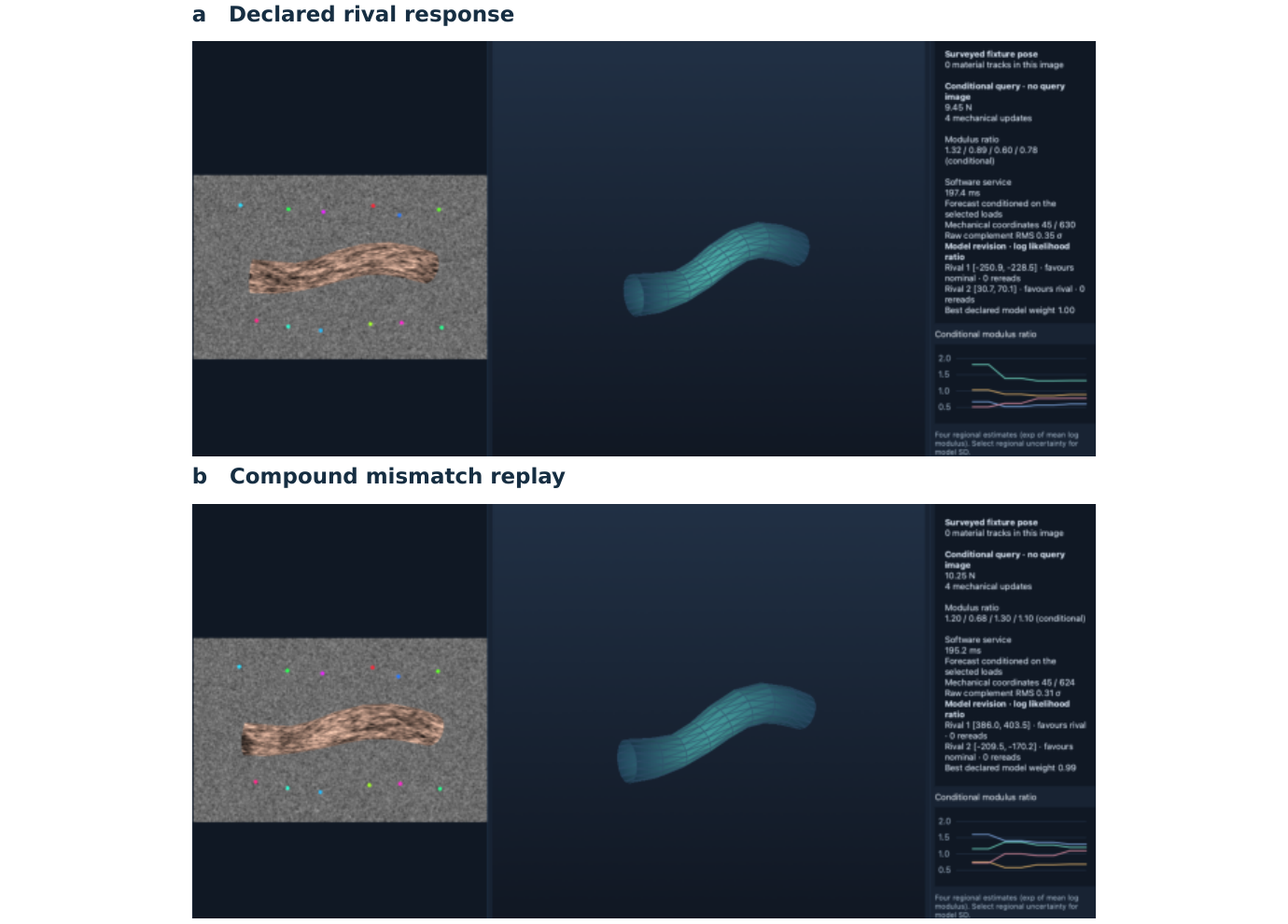}
\caption{Cropped native captures from two separate synthetic replays.
The left view in each capture shows observed displacement support.
The right view displays a conditional deformation forecast, and the sidebar
records model diagnostics available in the replay. Panel (a) evaluates declared
rival responses. Panel (b) illustrates a compound mismatch with unresolved
comparison evidence. Both use recorded input.}
\label{fig:app}
\end{figure}

The C++/Qt/VTK replay displays the estimated trajectory and observed support,
the neutral surface, and a forecast under a withheld load. It can show model
diagnostics from the paired replay. Figure~\ref{fig:app} uses two original
captures from the separate synthetic replay demonstrations. The demonstration
does not run the two-stage policy used in the main results. The Python paired
estimator exports the observation indices, admission decisions, forecast
version, bounds and actual archive reads. The Hugging Face companion
(v1.1.0) supplies the experiment configurations, packet witness and replay
instructions for both forms of model comparison \citep{mechanicalevidencev11}.

\begin{figure}[tb]
\centering\includegraphics[width=\linewidth]{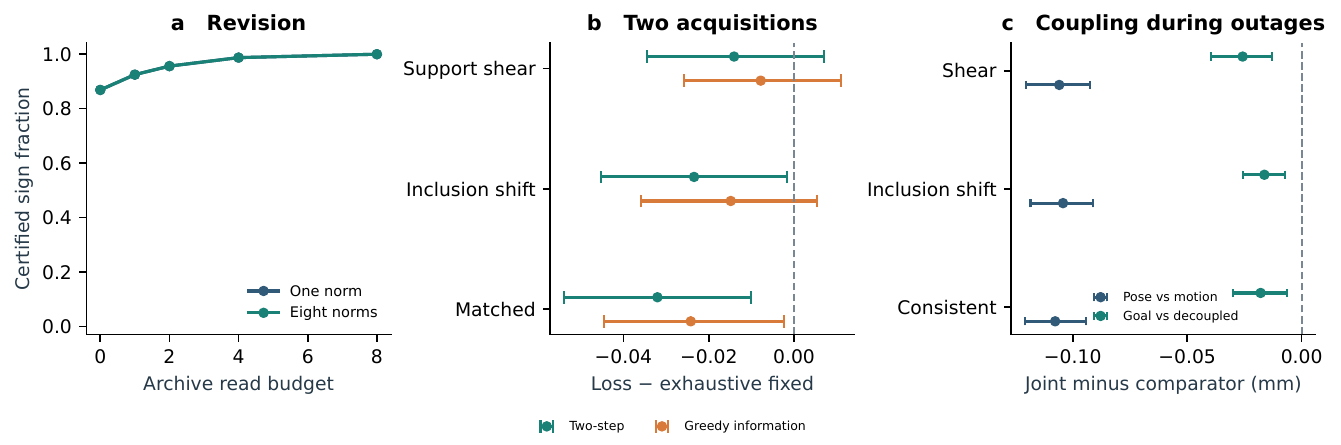}
\caption{Evaluation of three decisions. (a) Fraction of proposed comparisons whose sign is certified under a per-comparison raw reread budget. (b) Paired two-action decision loss in the beam model, relative to exhaustive fixed acquisition. (c) Pose and withheld mechanical response errors during synthetic rigid-map outages, relative to the relevant control. Intervals are 95\% paired bootstraps over simulated specimens.}
\label{fig:reduced_decisions}
\end{figure}

\begin{figure}[tb]
\centering\includegraphics[width=\linewidth]{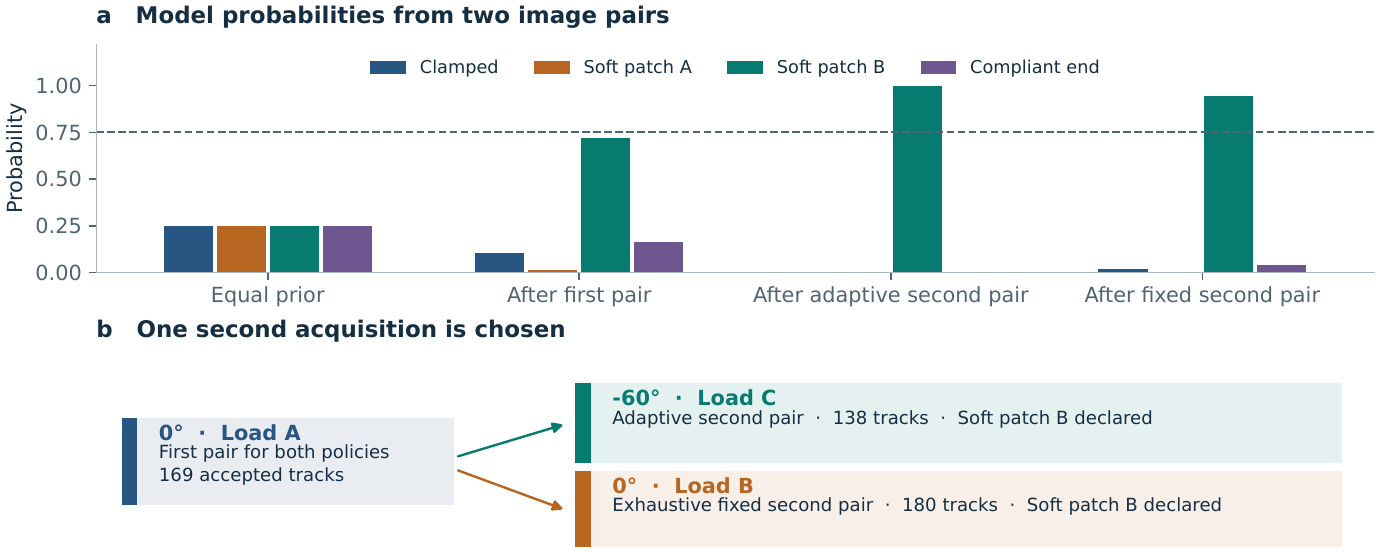}
\caption{Acquisition example \texttt{con-063} from the separate 96-specimen catalogue cohort. (a) After the common first action, soft patch B is the most probable explanation but is below the 0.75 declaration threshold (dashes). (b) The adaptive policy then moves to \( -60^\circ\) for load C, while the exhaustive fixed policy stays at \(0^\circ\) for load B. Both finally declare the correct class. The example is the first catalogue case satisfying the documented illustration criteria, with aggregate comparisons reported separately.}
\label{fig:supplement-acquisition-episode}
\end{figure}

\section{Image-based acquisition and forecast calibration}
Figure~\ref{fig:supplement-acquisition-episode} shows a declared case in
the separate active acquisition study.

The planner starts from independent unit-normal coordinates \(\eta\) with a common
design \(H_i\) for the first reading. The conditional covariance and gain are
\(C_i=(I+H_i\tr H_i)^{-1}\) and \(K_i=C_iH_i\tr\). Under class \(k\) the second action
has conditional mean \(\mu_{jk}-H_jK_i\mu_{ik}+H_jK_i z_i\) and covariance
\(I+H_jC_iH_j\tr\). The last term of the mean is shared across classes, so its
translation integrates out of the decision risk. Class-conditional densities
are evaluated on scrambled Sobol samples drawn equally from each class with a
uniform mixture proposal. For each first reading, risks for the allowed second
actions use the posterior class weights. Exhaustive fixed design minimizes
expected loss over ordered pairs. Two-stage design minimizes the expected
conditional minimum for each first action and recomputes the second action
from the measured first support. Identical raw factors update mechanics for
both policies.

Development, adequacy calibration, and confirmation used 20, 48 and 120
simulated tubes. The latter comprises 96 catalogue and 24 compound cases.
Independent tetrahedral assemblies generate test displacements. Wedge
models form the catalogue. Clear or partially occluded views, nominal
thickness, and family are balanced within their declared populations.
Within each hypothesis, the test varies the physical parameters and geometry.
The force and thickness coordinates are nuisance variables. The resulting
posterior cannot establish separate globally identifiable values from two
loads. Inference outputs and simulated truth have separate digests. Analysis
uses specimens, with resampling within class and visibility strata.

\begin{table}[htbp]
\centering\small
\caption{Confirmed view and load decisions under the two-slot and
\(60^\circ\) budgets. RMS is the mean specimen RMS on the withheld-load field.
The inadequacy gate is evaluated separately.}
\begin{tabular}{lrrrrr}
\toprule
Policy & Loss & Wrong & Unresolved & RMS (mm) & Compound flags (of 24)\\
\midrule
Exhaustive fixed & \RFixed & \RFixedWrong & 21 & 0.077 & \RFixedRejectCompound\\
Two-stage & \RAdaptive & \RAdaptiveWrong & 21 & 0.077 & \RAdaptiveRejectCompound\\
Greedy & \RGreedy & 9 & 20 & 0.084 & 3\\
Random & \RRandom & 9 & 25 & 0.085 & 3\\
\bottomrule
\end{tabular}
\end{table}

In the further split-calibration study, 24 earlier specimens determine the
empirical fixed pair and 24 different specimens determine band sizes. No
new geometry enters fitting. The follow-up has 64 catalogue and 16 compound
tubes generated after choices were frozen, with different geometry families.
Within the catalogue, constant bands cover 60, 59, and 60 of 64 specimens for
nominal fixed, adaptive, and empirical fixed acquisition. Scaled bands cover
\FFixedBand{}, \FAdaptiveBand{}, and \FEmpiricalBand{} respectively.
The nominal rate labels the calibration rule. With a family shift the actual
coverage is an empirical result. The paired adaptive minus fixed decision loss
was 0.016 (95\% interval \([-0.020,0.055]\)). The empirical fixed minus nominal
fixed change was \(-0.039\) (\([-0.105,0.027]\)). The zero-loss oracle only
shows retrospective headroom over the catalogue. It uses realized images and
labels to choose a different pair per tube.

\section{Complementary geometry, coupling and design controls}
\paragraph{Mechanical information at fixed visual support}
At matched tracks, the median and projected-complement geometry proposals
gave displacement RMS values of 0.248 and 0.251 mm. Training a graph
correction solely for geometric RMS reduced geometric noise while worsening
the material estimate. Task-aware training mitigated that loss, while
matched pointwise and classical controls left a graph-specific gain unsupported.
The relative material-effect error is the norm of the forecast minus the
reference material-induced displacement, divided by the reference effect norm.
A directional diagnostic combining measured loads detected 7/10 separate
compound shifts versus 1/10 for the packet residual norm. It detected 1/10
isolated support changes and 0/10 independent mesh-assembly shifts.
Absolute diagnostic performance therefore depends on what the observed
loads expose.

\paragraph{Shared-reference coupling}
The linearized model contains regional compliance, persistent neutral-reference
error and a pose perturbation. Neutral frames and rigid datums anchor pose
and reference. Each raw factor enters a hypothesis once. The recursive
update preserves cross-time reference dependence and agrees with Gaussian
batch conditioning. This model tests reciprocal effects with simulated scalar
displacements. The separate moving-camera trial tests pose recovery with image
measurements.

Across 96 independent beams, during outages of the rigid observations, joint estimation reduced the pose metric from 0.213 to 0.107 mm (translation and slope scaled at the tip). The paired change was \(-0.106\) mm (95\% interval \([-0.114,-0.098]\)). Against the decoupled material estimator, mean absolute compliance error fell from 0.159 to 0.139 and hidden response RMS from 0.071 to 0.051 mm. Pose coverage was 94.3\%, close to the motion-only 94.1\%. Simultaneous 95\% mechanical coverage fell from 97.2\% for the compatible model to 68.0\% under unmodeled shear, despite improved point accuracy relative to decoupling. Separate moving-camera RGB-D trials showed a common-support pose benefit from fixed mechanics. Adaptive heterogeneous feedback did not improve recovery counts over fixed mechanics on those image sequences.

The refinement study found mean held response errors of 0.073 mm for the coarse model, 0.0412 mm for the full model and 0.0409 mm for model averaging over 192 test specimens. Pointwise coverage at nominal 90\% was 64.4\%, 93.1\% and 91.7\%, respectively. The probability-threshold rule stayed coarse in all 192 cases. The posterior can support a better deformation forecast without supporting a confident revision of the material map. The fixed full model is a strong comparator.

At two actions, the fixed plan used a deflection measurement and the rotation gauge. In the matched beam regime, optimal open-loop risk computed by quadrature was 0.175, versus 0.156 for the contingent policy. Independent simulated outcomes gave losses of 0.167 and 0.135 (change \(-0.032\), 95\% interval \([-0.054,-0.010]\)). The direction persisted for shifted inclusions, with a smaller improvement. Under support shear the paired interval crossed zero. The retrospective oracle's matched-regime loss was 0.031. Mean in-domain loss here includes wrong declarations and abstentions. This result demonstrates adaptive model discrimination at equal scalar sensing cost. It does not imply that an adaptive camera/load policy improves full RGB-D mapping. In the 48-specimen rendered closed loop at the same four slots and travel, adaptive and exhaustive fixed total hidden-field errors were 3.58\% and 3.47\%, respectively, with an inconclusive paired difference.

\section{Causal alignment of physical force histories}

A time-dependent forecast should use only kinematic stimulus information
available at the forecast origin. The force comparison here freezes a single
crosshead threshold from two source histories before opening the held force
tails. The first crossing defines the time origin on each later trace.
The changes from a trace-specific retrospective plateau alignment were at
most 0.02 s. A two-mode Prony fit attained \CausalProny{} N mean RMS over
the three held repeats. The repeated force histories and the optical field
come from the same specimen. The 36 optical fields are derived from measured
stereo images and their common support is a retrospective evaluation mask.

\section{Measured material studies}

\begin{figure}[tb]
\centering\includegraphics[width=\linewidth]{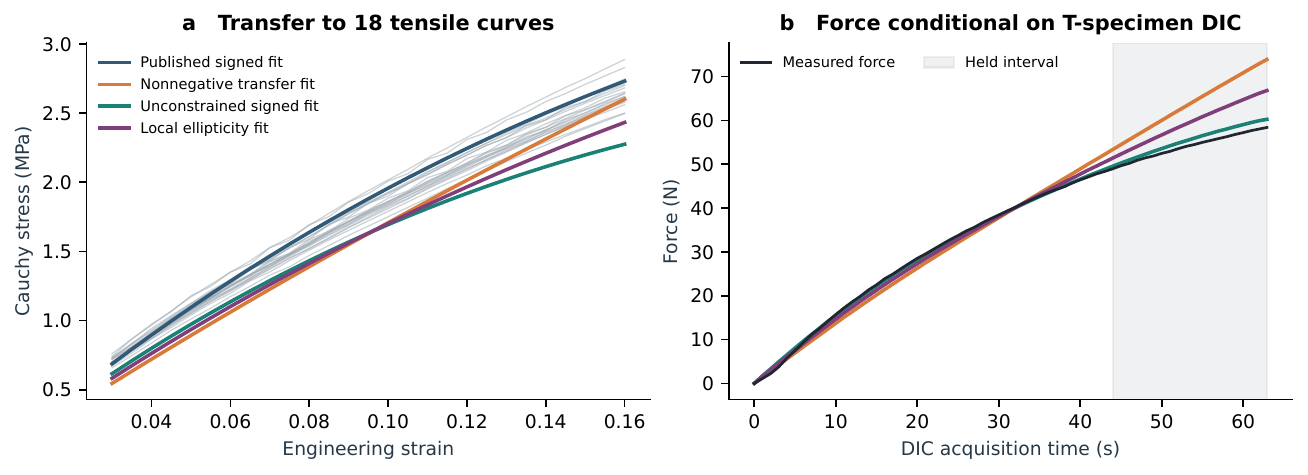}
\caption{Measured polyurethane study. (a) Predictions compared with 18 independently recorded tensile curves. (b) Force reconstructed from measured displacements of the T-shaped specimen. The shaded interval contains the held time samples.}
\label{fig:tensile}
\end{figure}

\begin{figure}[tb]
\centering\includegraphics[width=\linewidth]{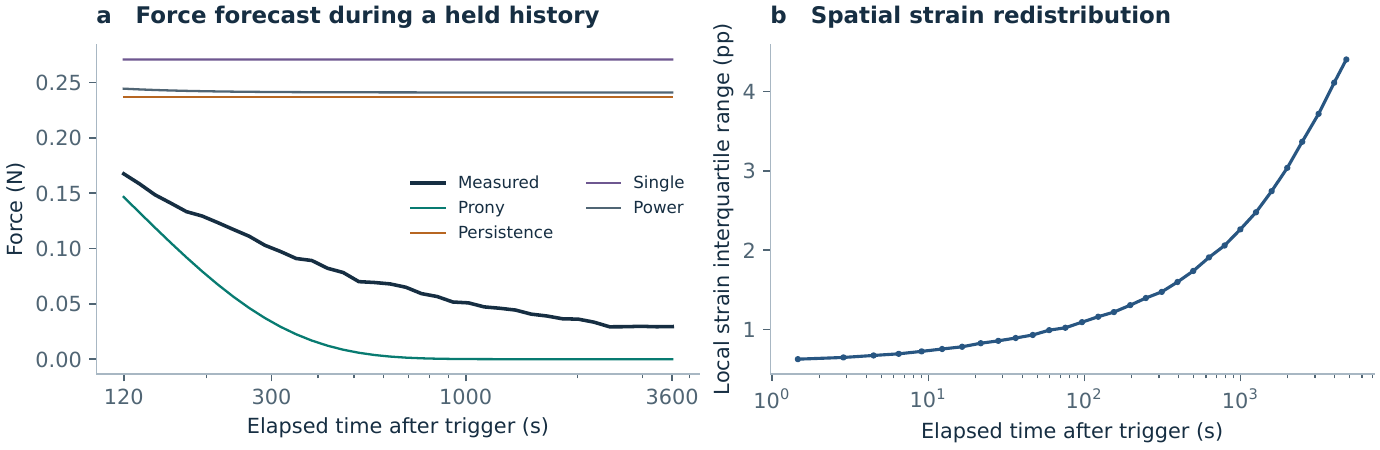}
\caption{Measured elastomer response. (a) Force forecasts for one held history aligned at the source-calibrated trigger. Only the first 60 s of this history fit amplitudes. (b) The measured strain interquartile range from stereo digital image correlation in a separate history of the same specimen. The differences between quartiles describe spatial variability rather than uncertainty in force.}
\label{fig:forcehistory}
\end{figure}

The polyurethane calculations use a 2.3 mm specimen thickness and a
0.021 mm per pixel scale. Frames 1--43 fit the force response, frames 44--63
check conditional force prediction, and independent tensile data at
0.03--0.16 engineering strain check stress transfer.
The local ellipticity constraint covers over 96\% of the measured
virtual-work area at each frame for the reported raw triangulation.
The released coefficients reproduce the 0.088 MPa tensile error.
The exact original stochastic fields used to fit those coefficients are
unavailable. Direct and QR work-space solves agree at the corresponding weights.

For the elastomer, 3348 sites meet the intersection-error criterion of
0.2 mm across 36 mapped stereo frames. Between 20 and 4760 s the crosshead
changed by less than 0.001 mm, while local axial-strain interquartile range
rose from 0.78 to 4.41 percentage points. The force fit uses force records
independently of these image data. Mean held-period force RMS from the
single-exponential and power-law comparators is \CausalSingle{} and
\CausalPower{} N, respectively.

\section{Canonical evidence and predictive validation}
For a fixed row contract the whitened model is
\(z_j=B_j(u_{hj}+T_j\eta)+\epsilon_j\), with \(\epsilon_j\) standard
normal and a shared standard normal \(\eta\).
Let \(m_{hj}=B_ju_{hj}\) and \(D_j=B_jT_j\).
Integrating \(\eta\) adds, to the conditional log likelihood at zero,
\(\frac12v_h^\mathsf{T}C^{-1}v_h-\frac12\log|C|\), with
\(C=I+\sum_jD_j^\mathsf{T}D_j\) and
\(v_h=\sum_j(D_j^\mathsf{T}z_j-D_j^\mathsf{T}m_{hj})\).
The data-dependent terms are \(b_j^\mathsf{T}u_{hj}\) and
\(D_j^\mathsf{T}z_j=T_j^\mathsf{T}b_j\), both computable from
\(b_j=B_j^\mathsf{T}z_j\). This equality holds for each packet,
so the same sensing event cannot contribute more than once. The
observation operator and covariance are shared with the raw archive
reference. The exact statistic retains the relevant surface responses
under this operator. It does not reconstruct the original observations.

For the reserved check, the fitted calibration distribution under
hypothesis \(h\) has mean \(C^{-1}v_h\) and covariance \(C^{-1}\).
A new whitened packet has predictive covariance
\(I+D_*C^{-1}D_*^\mathsf{T}\), expressed in the fixed
pre-reveal diagnostic directions. We use the smaller normalized
innovation energy of the two hypotheses. The split-calibration rank is
\(\lceil(n+1)(1-\alpha)\rceil\), with \(\alpha=0.10\) and \(n=20\)
within each rival-family and history stratum. Pooling compatible
mechanisms within a stratum calibrates the declared mixture.
It does not establish a rejection bound conditional on each
mechanism or guarantee detection of arbitrary discrepancies.

\paragraph{Short histories}
Three initial pairs, a single late patch and one additional acquisition
formed a separate 120-specimen confirmation. On 80 compatible cases the
combined policy and full archive followed by guided acquisition made
the same declarations. The former read 2.9625 of three historical
packets on average and had loss 0.0875 versus 0.1000 for the raw
archive alone (paired interval for the difference
$[-0.0406,0.0188]$). It committed to an inadequate hypothesis in all
40 compound cases. This test had no independent adequacy probe.

\paragraph{Long histories}
Of 288 confirmation specimens, 192 are compatible (96 for each
mechanism in their binary proposal) and 96 compound. The compatible
rates are calibrated on an independent 120 specimens. Development
enumerates extra actions on 72 specimens and freezes four extra
retention directions, the projected fixed comparator, and the
16-dimensional predictive check at the side station and load 5.
The final confirmation uses disjoint seeds. Among compatible specimens,
four additional directions avoid 37.5\% of archive read bytes, compared
with 21.6\% for the original basis. The pooled rates also include
compound cases, where relative decisions were easier. The diagnostic
check requires a new admitted image pair.

\paragraph{Sensitivity to the number of diagnostic directions}
We replayed the archived scores on the same reserved pair and kept the
relative likelihood rule unchanged. Each residual score uses the same
six compatible calibration strata, the same rank rule, and a separate
threshold for that score. The full space and the checks in 4 and 8
directions are secondary analyses on the confirmation specimens (Table~\ref{tab:diagnostic-sensitivity}).
The prespecified 16-direction thresholds and decisions reproduce
exactly. The 4-direction check produced fewer inadequate declarations
than the prespecified check in this replay. The 8-direction check had
the fewest compatible deferrals among the projected checks. These
exploratory outcomes do not select a new operating dimension.

\begin{table}[htbp]
\centering\small
\caption{Diagnostic sensitivity on the same reserved RGB-D pair.
Counts refer to 96 compound and 192 compatible specimens.
Differences are rule minus full residual, in percentage points,
with pointwise 95\% intervals from 10,000 paired specimen bootstrap
replicates stratified by family, history, visibility, and true class.
Calibration thresholds are held fixed during resampling.}
\label{tab:diagnostic-sensitivity}
\setlength{\tabcolsep}{4pt}
\begin{tabular}{@{}lrrrr@{}}
\toprule
Rule & \shortstack{Inadequate\\(/96)} & \shortstack{Deferrals\\(/192)} &
\shortstack{\(\Delta\) inadequate\\(pp, 95\% CI)} &
\shortstack{\(\Delta\) deferrals\\(pp, 95\% CI)} \\
\midrule
\adequacysensitivityrows
\bottomrule
\end{tabular}
\end{table}

\paragraph{Episode trace}
For compound specimen \texttt{con-016}, the front end admitted eight
pairs at the central station and archived 41248 bytes of displacements.
The original basis reread three packets (15480 bytes). With four
additional directions the map certified the homogeneous hypothesis
without reading a packet. The exact historical log odds for rival versus homogeneous response were \(-48.41\).
The reserved side-station measurement under load 5 produced
208 accepted tracks. Adding it moved the raw log odds to \(-58.07\).
The predictive score was 7.52, exceeding the calibrated cutoff of 1.50.
The ungated rule declared the homogeneous hypothesis, while the
predictive check deferred. The conditional forecast still erred by
0.154 mm under the withheld load, compared with 0.190 mm with history
alone. These are evaluator errors against the simulation and were
unavailable to the policies.

\clearpage

\bibliographystyle{unsrtnat}
{\small\raggedright\setlength{\bibsep}{.45pt}\bibliography{references}}
\end{document}